\documentclass[11pt]{article}
\usepackage[letterpaper,margin=1in,headheight=15pt]{geometry}
\usepackage[T1]{fontenc}
\usepackage{lmodern,amsmath,amssymb,booktabs,graphicx,adjustbox,placeins,microtype}
\usepackage[round,authoryear]{natbib}
\usepackage{caption,xcolor,fancyhdr}
\definecolor{ink}{HTML}{173858}
\definecolor{link}{HTML}{186283}
\usepackage[colorlinks=true,linkcolor=link,citecolor=link,urlcolor=link,pdftitle={Conformal Prediction Under Calibration Data Leakage in Language Models},pdfauthor={Renjitha Kulavil and Hari Prasad}]{hyperref}
\renewcommand{\arraystretch}{1.1}
\title{\bfseries\color{ink}Conformal Prediction Under\\[4pt]Calibration Data Leakage in Language Models}
\author{Renjitha Kulavil\thanks{Equal contribution.}\\\small\texttt{renjithak0@gmail.com}\and Hari Prasad\footnotemark[1]\\\small\texttt{h4ri.prasad@gmail.com}}
\date{}
\begin{document}
\maketitle
\begin{abstract}
Conformal prediction is increasingly used to quantify uncertainty in language models. Its reliability, however, can be compromised when examples used for calibration have already been encountered during fine-tuning. The extent to which such exposure affects prediction coverage remains poorly understood. We investigate this problem through controlled experiments across 48 fine-tuned checkpoints spanning eight model-benchmark settings. By varying the calibration pool while holding the trained model and test questions fixed, we isolate the effect of calibration exposure on empirical coverage. Across three MMLU splits with Qwen2.5-1.5B, two epochs of answer-letter supervision reduce coverage from 90.0\% with reserved calibration examples to 59.1\% with exposed examples at a nominal 90\% target. Mean prediction set size decreases from 2.28 to 0.98 options, with 8.2\% of prediction sets empty under exposed calibration. Even when only half of the calibration examples are exposed, coverage averages 81.1\%. The magnitude of coverage degradation varies across models, supervision strategies, nonconformity scores, and random seeds. In a retrospective comparison, a cumulative score improves exposed coverage to 85.3\% on the reference task while increasing mean prediction set size to 2.54. We further examine which examples lose coverage, why text-based membership scores can fail to detect these effects, and whether pre-exposure checkpoints can help estimate replacement calibration thresholds. An observational analysis of DBpedia-14 illustrates the difficulty of attributing undercoverage to historical training exposure. Our findings highlight the importance of calibration data provenance for reliable uncertainty quantification in language models, while leaving the prevalence and magnitude of incidental exposure unresolved.
\end{abstract}
\section{Which examples determine the threshold?}
Consider a developer who fine-tunes on public question--answer pairs and later draws calibration examples from a benchmark. Even if evaluation questions are held out, some calibration answers may already have contributed gradients. How much does that matter for the prediction sets returned to users?

Conformal prediction for multiple-choice models uses a labelled sample to turn option probabilities into sets of answers \citep{kumar2023cpmcqa}. Work on nonexchangeable scores and contaminated calibration distributions studies departures from the usual sampling assumptions \citep{barber,clarkson}. Training overlap itself has a precedent. \citet{fang} found smaller sets and undercoverage when training and calibration examples overlapped on Covtype. In language models, \citet{hidayat} simulate leakage on multiple-choice benchmarks to study detection. We connect these settings by varying supervision, calibration overlap and score choice on multiple-choice language models. We keep labels intact and ask how much test coverage changes when we switch calibration pools at a fixed checkpoint. This isolates a change that a before-and-after accuracy comparison alone cannot measure.

\paragraph{A concrete example.}
Suppose a model assigns four choices probabilities $(0.55,0.30,0.10,0.05)$ and the second is correct. A probability cutoff of 0.05 admits all four choices, while 0.38 admits only the first. The model gives the same incorrect top answer both times. The first set still contains the correct choice and the second misses it. A second question with probabilities $(0.35,0.30,0.20,0.15)$ would receive an empty set at 0.38. These are illustrations. The measured cutoffs in our main experiment average 0.055 and 0.384.

\paragraph{Three questions.}
First, how much of the change in coverage can be reproduced by changing only the calibration examples? Second, how does that change depend on the learning objective and the definition of a score? Third, what can an evaluator learn from the model's outputs if the provenance of individual examples is unknown? The last question motivates experiments with membership scores and an earlier checkpoint. We keep those analyses separate from the primary comparison because they require additional information and assumptions.

\section{Background and related evidence}
\subsection{From option scores to a coverage statement}
A point prediction chooses one answer. A set-valued prediction can include several plausible answers, allowing a user to trade the number of candidates against the risk of excluding the correct one. On a four-choice task the rule that always returns all four options attains perfect coverage while eliminating no distractors. This is why we report set size and, where relevant, the frequency of empty sets alongside coverage. A mean size of one does not imply that every row receives a single answer.

Two distinct sources of randomness enter the usual marginal claim. The calibration sample determines a random threshold and a new test row determines whether the label lies below it. A finite test evaluation estimates coverage for one realized threshold. Even under ideal sampling, that estimate need not equal the nominal target. Similarly, marginal validity does not require 90\% coverage within every subject or confidence group. The comparisons below ask whether changing the source of the threshold produces a systematic difference on identical test rows.

\subsection{Overlap, contamination and distribution shift}
The relevant difference can arise even when both pools began as random draws from the same benchmark. After the model has been fitted to one of them, its scoring function depends on that pool. A held-out observation and a fitted observation can therefore have different scores even if they have similar topics, lengths and answer frequencies. This distinguishes provenance from a visible shift in the mixture of questions. Both can occur together in historical data.

The broader literature provides several points of comparison. \citet{barber} study departures from exchangeability. \citet{clarkson} study how contamination of calibration data affects split conformal prediction. The overlap experiment of \citet{fang} is especially close in design. We extend this empirical question to instruction-tuned language models, where the same answer can appear as a letter, a phrase, or part of a longer supervised sequence. Changing the presentation changes what the optimization objective rewards. The multiple-choice setting also makes it possible to measure the entire candidate set directly, without a judge for semantic equivalence.

A membership detector and a calibration audit have different outcomes of interest. A detector ranks rows according to evidence that they entered training. A calibration audit asks where a particular order statistic of their true-label scores lies relative to the test distribution. For example, a model could assign unusually high probability to the text of a memorized question yet have little advantage in choosing its answer. Conversely, training on the final letter can affect option probabilities with little change in the likelihood of the prompt. We examine both possibilities empirically.

\section{Design}
For each seed we randomly partition 4,000 benchmark rows into an exposure pool $E$ and a reserved pool $U$ of 1,000 each, plus 2,000 test rows $T$. Only $E$ enters our supervised intervention. Earlier training histories are unknown. We normalize conditional letter likelihoods across options. For probabilities $p$, use the least ambiguous classifier (LAC) score \citep{sadinle} $s(x,y)=1-p_y(x)$ and return $\{y:s(x,y)\le q\}$. We allow empty sets.

For exchangeable calibration and test scores, choosing the $k$th smallest calibration score with $k=\lceil0.9(n+1)\rceil$ gives at least 90\% marginal coverage by the uniform rank argument with random tie breaking. Including ties can only increase coverage. Training selectively on calibration rows removes the usual justification for exchangeability. Undercoverage here is compatible with the theorem.

For target coverage $\tau=1-\alpha$, the threshold throughout the unweighted analyses is
\[
 q=s_{(k)},\qquad k=\lceil(n+1)\tau\rceil .
\]
Here $s_{(k)}$ is the $k$th smallest true-label score, counting from one. At 90\% coverage we use rank 901 for 1,000 rows and 721 for 800. The confidence-weighted experiment uses the weighted analogue in Section~\ref{sec:weight}. Appendix~\ref{sec:record} documents the change from the original implementation.

Let $C_A^m$ denote test coverage in percent for model $m$ calibrated on pool $A$. We report raw coverages and a baseline-adjusted contrast in points,
\[
 D=(C_E^1-C_U^1)-(C_E^0-C_U^0),
\]
where 0 and 1 denote the models before and after fine-tuning. The adjustment subtracts the initial pool imbalance. We use all 1,000 rows per pool for descriptive results. We also report $D_{800}$, averaging 100 random subsamples per pool without replacement within draws. We pair the draws across checkpoints.

\subsection{What the contrast measures}
For a fixed model $m$ let $\widehat F_T^m$ be the empirical CDF of the true-label test scores. Write $q_A^m$ for the threshold estimated on $A$. The unadjusted contrast is exactly
\[
 C_E^m-C_U^m=100\{\widehat F_T^m(q_E^m)-\widehat F_T^m(q_U^m)\}.
\]
If $q_E^m<q_U^m$, the magnitude is the percentage of test scores in $(q_E^m,q_U^m]$. This identity uses no approximation and holds in the presence of ties. For LAC, the probability cutoff is $1-q$. A lower score threshold demands higher probability for inclusion. At fixed model and prompt the resulting sets are nested for every test row, so we can identify precisely which answers disappear.

The test rows do not enter either primary threshold. Computing both coverages on the same rows removes variation due to changing the test mix. Subtracting the pre-training contrast addresses an observed imbalance between the two pools before the intervention. This adjustment does not give the unobserved scores that the trained model would have assigned each row had its training set been different. In particular, $D$ can change if fine-tuning affects the two pools differently for reasons other than direct memorization. We therefore show both the raw comparison and its adjustment.

\subsection{Interventions and controls}
We use Qwen2.5-1.5B-Instruct on MMLU as the reference because earlier experiments had already suggested a large effect there. The extension varies the model on MMLU or the benchmark with Qwen2.5-1.5B. This design covers eight combinations, a subset of the full cross of five models and four benchmarks. It cannot estimate all model-by-benchmark interactions.

\begin{description}
\item[Letter supervision.] The model sees the evaluation prompt with lettered options. Only the correct letter continuation contributes supervised loss. One and two passes over the same 1,000 training rows provide a within-trajectory comparison.
\item[Rephrased supervision.] The options retain their identities. Both the formatting and the answer change. The supervised continuation gives a sentence with the letter and option text. This tests whether a surface change is sufficient to attenuate the effect.
\item[Answer text without options.] Training supplies the question and uses the correct option text as the completion. At evaluation the model must again select among lettered choices. This comparison changes both the task and the target representation.
\item[Whole item.] The language-model objective includes the prompt and the answer. The number of supervised tokens per item differs from the letter arm, so an epoch is a count of passes and does not imply an equal gradient on the answer.
\item[Mixed training.] The 1,000 letter examples are shuffled with 9,000 first-turn conversations. This controls the count of exposed rows per pass while changing the surrounding training distribution, update count and relative loss weight.
\item[Raw text.] An auxiliary experiment trains on the question and options without appending the correct answer. It tests whether recognizable text membership can coexist with near-target calibration.
\end{description}

These interventions change training. In contrast, varying overlap at calibration time holds the trained model fixed and changes only the composition of the calibration sample. This distinction is essential when interpreting a small effect under dilution. One in ten training examples being a benchmark row is a different intervention from one in ten calibration rows having been trained on.

\subsection{Evidence and uncertainty}
The reference and breadth experiments address different questions. The reference study tests whether any practically detectable loss persists when the training format or mixture changes. The breadth study tests for a larger loss across models and datasets. The internal protocols specify a 1.5-point loss for the first comparison and five points for the second, measured by $D_{800}$ in at least two of three seeds. At a 90\% target, five points corresponds to half the nominal ten-point error budget. These are effect-size criteria, distinct from significance tests. The records give no formal power calculation for the cutoffs. The accuracy-based predictor has a separate three-point mean absolute error tolerance.

The main analysis comprises 15 reference checkpoints, 30 additional two-epoch checkpoints and three observations from a single whole-item trajectory. Six earlier evaluations support the membership study and reuse splits. We exclude them from the main count. The hidden-state and historical analyses have separate samples. Appendix~\ref{sec:record} gives the protocol dates, completion status and deviations.

For each comparison we give equal weight to available seeds unless reporting individual runs. Pooled checkpoint errors give equal weight to checkpoints, so settings with more arms or seeds contribute more. Repeated passes on the same rows, common base models and repeated benchmark questions produce dependence. We do not interpret 48 checkpoints as 48 independent replications.

\begin{table}[htbp]
\centering\small
\caption{MMLU, Qwen2.5-1.5B. Means over three seeds. Test accuracy and coverage are percentages. Size and empty-set rate refer to calibration on $E$. Within each seed, both pools use the same checkpoint.}
\label{arms}
\begin{tabular}{lrrrrrrr}\toprule
Training (epochs) & Test acc. & \shortstack{Reserved\\$C_U^1$} & \shortstack{Exposed\\$C_E^1$} & Size & Empty (\%) & $D$ & $D_{800}$\\\midrule
Letter (1) & $60.9$ & $89.4$ & $77.5$ & 1.56 & $0.0$ & $-11.5$ & $-11.5$ \\
Letter (2) & $58.4$ & $90.0$ & $59.1$ & 0.98 & $8.2$ & $-30.4$ & $-30.3$ \\
Rephrased (2) & $59.9$ & $89.4$ & $63.6$ & 1.10 & $3.6$ & $-25.4$ & $-25.4$ \\
Answer text (2) & $58.8$ & $89.3$ & $88.3$ & 2.24 & $0.0$ & $-0.6$ & $-0.4$ \\
Mixed (1) & $58.6$ & $89.6$ & $86.6$ & 2.10 & $0.0$ & $-2.6$ & $-2.5$ \\
\relax\\[-1em]\bottomrule
\end{tabular}
\end{table}

\section{What changes on MMLU?}
We adapt Qwen2.5-1.5B-Instruct on MMLU \citep{qwen2024qwen25,hendrycks2021mmlu} with rank-16 LoRA \citep{hu2022lora}. In the main arm we supervise the correct letter after the evaluation prompt. Mean accuracy on $E$ rises from 60.0\% to 91.1\%, while test accuracy falls from 60.2\% to 58.4\%. On the resulting model, switching from $U$ to $E$ costs 30.8 coverage points (Table~\ref{arms}). Sets shrink from 2.28 options on average to 0.98. A mean near one masks a practical failure. On 8.2\% of test rows the procedure returns no option at all.

The three adjusted effects are $-32.25$, $-30.90$ and $-28.15$ points. Their respective 95\% paired bootstrap intervals are $[-36.55,-27.85]$, $[-34.80,-27.10]$ and $[-32.45,-22.90]$ (rounded). We resample rows independently within each pool 2,000 times, sharing indices across checkpoints and test indices across thresholds. These percentile intervals describe item variability conditional on fitted models. They omit retraining variability and dependence among related questions.

\subsection{Reading the thresholds}
\begin{figure}[htbp]
\centering\includegraphics[width=\linewidth]{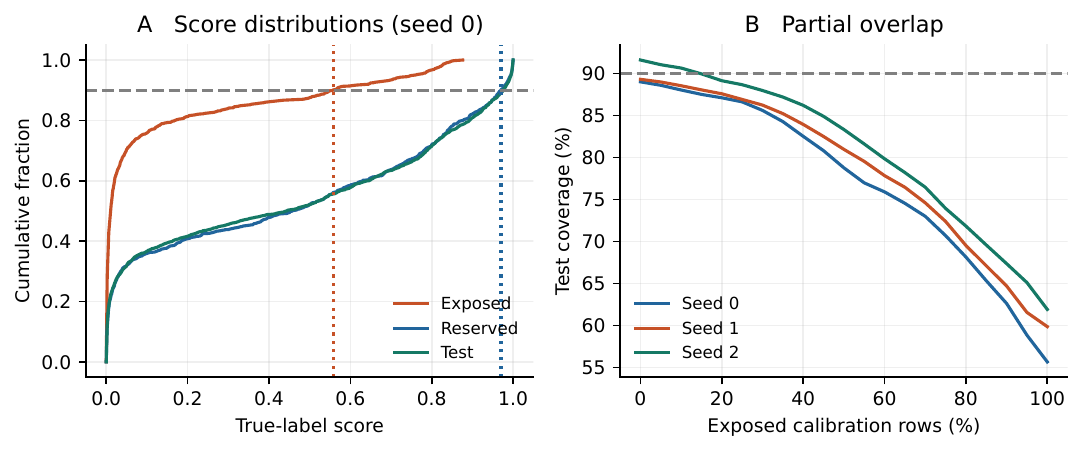}
\caption{MMLU after two epochs of letter supervision. Left, empirical score distributions with dotted vertical lines at the calibration thresholds. Right, each line averages 200 random draws at each five-point increment of overlap for a single seed. The table below uses a separate 500-draw calculation at selected fractions.}
\label{mechanism}
\end{figure}

Figure~\ref{mechanism} illustrates the two steps in calibration. The horizontal line in panel A marks the target probability. For the exposed pool, this level is reached earlier on the score axis. Projecting the two thresholds onto the green test curve gives different coverages despite identical test probabilities. Averages across seeds tell the same story. Under letter supervision the minimum probability required for admission rises from 0.055 with $U$ to 0.384 with $E$. With question and answer text alone the corresponding averages are 0.063 and 0.068.

\paragraph{Checking repeated questions.}
Disjoint indices are insufficient when a benchmark repeats the same question. We normalized case and whitespace in the concatenated question and ordered option texts, then omitted test rows matching either calibration pool. This removed 6, 10 and 4 rows in the three splits. Keeping both thresholds fixed gave exposed coverage of 55.7\%, 59.9\% and 61.9\%, respectively, compared with 89.0\%, 89.3\% and 91.6\% for the reserved pool. The resulting means are 59.2\% and 89.9\%. This sensitivity analysis addresses literal repetitions under the stated normalization. Paraphrases, reordered options and other semantic overlap remain possible.

\paragraph{Alternative summaries of the same experiment.}
The 90\% target minus exposed coverage is a 30.9-point shortfall. Reserved minus exposed coverage is 30.8 points. The average baseline-adjusted change is $-30.4$ points. These values are close here because reserved coverage is close to the target and the pre-intervention difference is small. They answer different questions. In particular, when the reserved pool itself misses the target, attributing the entire shortfall to the exposure intervention can be misleading.

\paragraph{Partial overlap.}
Holding training fixed, we draw 1,000 calibration rows with a specified fraction from $E$ and the rest from $U$. Across 500 draws per seed, mean coverage is
\begin{center}
\begin{tabular}{lrrrrrr}\toprule
Fraction from $E$ & 0\% & 10\% & 30\% & 50\% & 75\% & 100\%\\
Test coverage & 90.0\% & 89.1\% & 86.6\% & 81.1\% & 72.3\% & 59.1\%\\\bottomrule
\end{tabular}
\end{center}
Linear interpolation between the endpoints gives 74.6\% at half overlap. Why is observed coverage higher? For a population mixture with fraction $f<1$, score CDFs satisfy $F_f=(1-f)F_U+fF_E$. At its 90th percentile $q_f$, $F_E(q_f)\le1$ and $F_f(q_f)\ge0.90$ imply
\[
 F_U(q_f)\ge \max\{0,(0.90-f)/(1-f)\}.
\]
If test and reserved scores have the same distribution, this gives a population lower bound of 80\% at half overlap. Early losses can thus be limited even when exposed scores are very small. A finite sampled threshold and a finite test set introduce additional variation.

\paragraph{Changing supervision.}
Keeping the options but rephrasing the prompt and supervising a sentence containing the letter and option text still yields a large loss. Supplying only the question and supervising the answer text yields a small average contrast. This changes both input and target, so it cannot identify a necessary role for letters. Mixing 9,000 T\"ulu~3 conversations \citep{lambert2024tulu} into one epoch attenuates the contrast relative to one undiluted epoch. This changes update count and relative token weight. In seed 2 test accuracy drops to 54.55\%. We cannot extrapolate to a single occurrence in pretraining.

\FloatBarrier\section{How far does the effect travel?}
\begin{table}[htbp]
\centering\small
\caption{Additional settings. Full-sample $D$ in points for each available seed in order starting at seed 0. Both arms run for two epochs.}
\label{grid}
\begin{tabular}{llrr}\toprule
Benchmark & Model & Letter & Rephrased\\\midrule
MMLU & Qwen2.5-0.5B & $-22.9,\ -6.0$ & $-26.1,\ -5.0$ \\
MMLU & Qwen2.5-3B & $-30.1,\ -26.9$ & $-30.9,\ -26.3$ \\
MMLU & OLMo 2 1B & $-22.5,\ -24.5$ & $-16.4,\ -17.3$ \\
MMLU & SmolLM2-1.7B & $-24.7,\ -23.6$ & $-13.3,\ -15.7$ \\
ARC & Qwen2.5-1.5B & $-21.4,\ -21.3$ & $-22.9,\ -19.1$ \\
CommonsenseQA & Qwen2.5-1.5B & $-26.8,\ -29.5,\ -36.5$ & $-21.5,\ -21.8,\ -27.3$ \\
MedMCQA & Qwen2.5-1.5B & $-49.0,\ -40.8$ & $-41.8,\ -37.3$ \\
\relax\\[-1em]\bottomrule
\end{tabular}
\end{table}

Table~\ref{grid} varies one axis at a time. Every comparison in the table has lower coverage with $E$ than with $U$. On MedMCQA the two letter runs give 42.4\% and 47.1\% coverage with $E$. On Qwen2.5-0.5B seed 1, letter training reduces test accuracy from 44.8\% to 28.7\%. Its smaller adjusted loss accompanies a large deterioration in the model. The rephrased arm on that seed has $D_{800}=-4.5$, a smaller loss than the five-point replication criterion. We retain both runs.

\begin{figure}[htbp]
\centering\includegraphics[width=.97\linewidth]{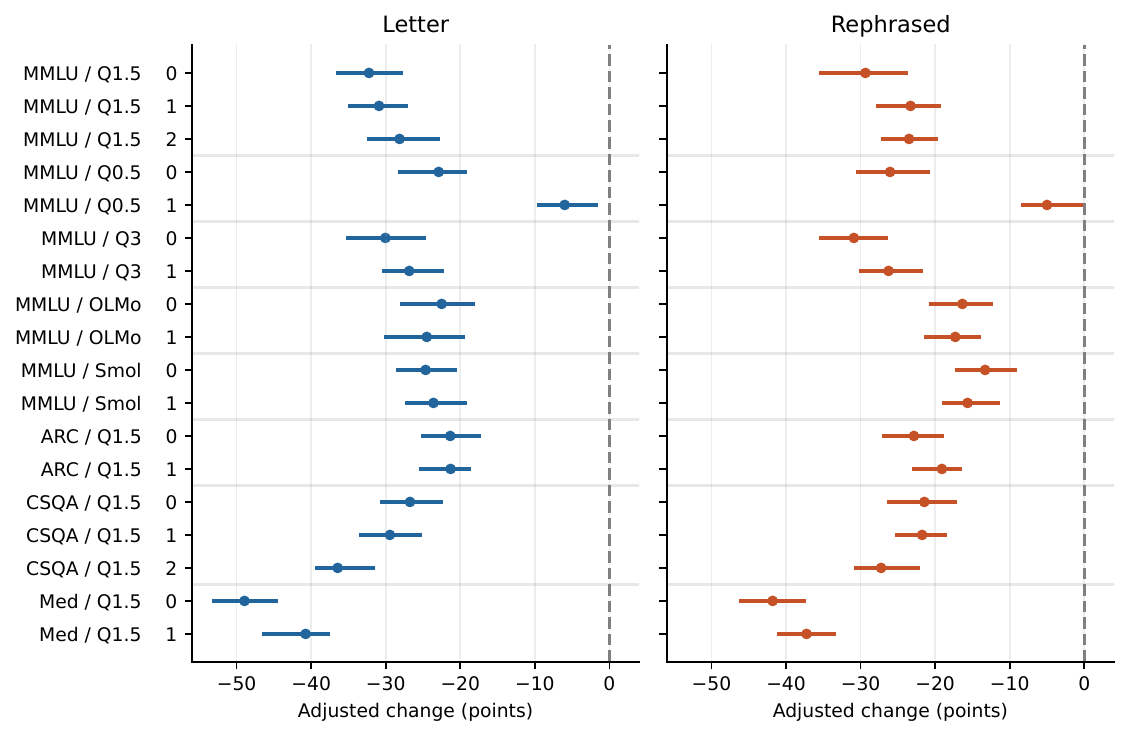}
\caption{All two-epoch comparisons for letter and rephrased supervision. Last digit on the left is the seed. Dots show full-sample $D$ and lines show paired 95\% item bootstrap intervals using 2,000 draws. Q denotes Qwen2.5 in billions of parameters, Smol denotes SmolLM2, and Med denotes MedMCQA. Intervals are pointwise and conditional on the checkpoints.}
\label{intervals}
\end{figure}

\paragraph{Item uncertainty and replication.}
Figure~\ref{intervals} separates within-run item variability from between-run differences. For example, the Qwen2.5-0.5B letter effect on seed 1 is $-6.0$ points with interval $[-9.45,-1.80]$. On seed 0 it is $-22.9$ points. A narrow interval for one run would miss this instability. We also recomputed intervals for the smaller effects in the reference study. In the mixed-training arm they are approximately $[-6.05,-0.15]$, $[-5.80,+0.25]$ and $[-5.30,+1.40]$ points. Passing a threshold based on the direction and size of point estimates does not imply that each seed yields a precise effect.

The figure uses a common random stream for the paired comparisons within each run. The primary three-seed intervals above use separate Monte Carlo draws. Neither set of intervals accounts for the many comparisons shown or the choice of setting after earlier exploratory work.

\paragraph{Whole-item loss.}
A separate MMLU trajectory with Qwen2.5-1.5B applies language-model loss across the prompt and answer. At three, five and ten epochs, exposed calibration gives 67.9\%, 56.7\% and 44.1\% coverage. Reserved calibration gives 89.2\%, 89.1\% and 88.9\%. The full-sample ten-epoch contrast is $-43.65$ points with bootstrap interval $[-47.00,-39.40]$. The ten-epoch $D_{800}$ of $-43.4$ exceeds the predicted loss of $27\pm5$ points in magnitude. All three observations share one training trajectory.

\paragraph{Can an accuracy gap predict the loss?}
Define $G$ by replacing each coverage in $D$ with top-one accuracy on the corresponding calibration pool. The prespecified predictor $-0.9G$ has mean absolute error 2.73 points on the 15 reference checkpoints. Across the 30 additional two-epoch checkpoints and three whole-item checkpoints, the error rises to 4.42 points, above the three-point tolerance ($r(G,D)=-0.843$). Using $D_{800}$ gives 4.43. The four checkpoints with exposed accuracy at least 98\% have mean absolute error 9.05 points versus 3.78 elsewhere. These checkpoint-weighted summaries share data and models. A change in confidence can move a quantile without changing any argmax. Moreover, observing $G$ requires a baseline and labelled controls. The relationship cannot certify coverage.

\section{Where the losses occur}
\subsection{Ordering test rows by baseline confidence}
We sort each seed's test rows by the base model probability assigned to the true answer and divide the ordered rows into five groups of 400. We use the baseline to avoid redefining the groups after exposure. Since the sorting criterion uses the answer key, group membership is a retrospective diagnostic. It cannot be assigned from the unlabelled prompt by this procedure. It also shares information with the coverage outcome, so a gradient across groups is not independent evidence of a general theory of difficulty.

\begin{figure}[htbp]
\centering\includegraphics[width=\linewidth]{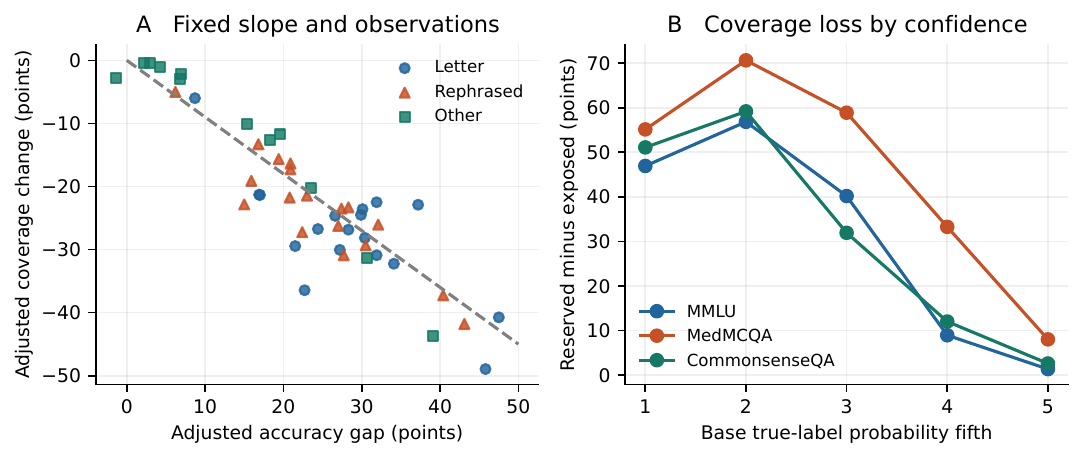}
\caption{Left, the 48 main checkpoints and the fixed accuracy-gap predictor. Points can overlap. Right, the within-model coverage contrast before baseline adjustment for letter supervision with Qwen2.5-1.5B. Group 1 contains the lowest true-label probabilities. Means use three MMLU, two MedMCQA and three CommonsenseQA seeds.}
\label{diagnostics}
\end{figure}

On MMLU, the losses from the lowest to highest confidence fifth are 46.9, 56.8, 40.2, 8.9 and 1.3 points. The largest loss is in the second group. One reason that the lowest group need not lose most is that an answer already excluded by the reserved threshold cannot disappear a second time. At the other extreme, an option assigned high probability may remain in both sets. The exact interval identity above puts the largest losses wherever the most test scores fall between the thresholds.

On MedMCQA the corresponding losses are 55.1, 70.6, 58.9, 33.2 and 8.0 points. In contrast with MMLU, there is substantial loss even in the fourth group. On CommonsenseQA, 30.4\% of test rows have empty sets and 69.6\% have singleton sets with exposed calibration. The mean cutoff is 0.825. Whenever the cutoff exceeds one half, two different options cannot both satisfy it. Under those conditions a nominally set-valued method can only give a single answer or abstain by returning nothing.

\subsection{Subject-level coverage}
We pool predictions within benchmark and subject for the reference model after two epochs of letter supervision. We retain subjects with at least 40 test appearances. An appearance is a row--seed pair, so the same benchmark row may count more than once. The appendix reports denominators and top-one accuracy to help distinguish thin subgroups from larger ones.

Across 53 MMLU subjects, 15 have exposed coverage below 50\%. Moral scenarios has 441 appearances and falls from 99.5\% to 22.2\%. College chemistry has 60 appearances and falls from 93.3\% to 25.0\%. Marketing retains 85.5\%. Across the 21 qualifying MedMCQA groups (including missing subject metadata), 15 are below 50\%. Dental falls from 91.9\% to 32.3\%, while psychiatry falls from 94.0\% to 62.7\%. These are descriptive summaries of question answering on a benchmark. They neither estimate clinical risk nor imply a subject-conditional conformal guarantee.

\paragraph{Why the slope can fail.}
For a four-choice question with the first option correct, moving from $(0.40,0.30,0.20,0.10)$ to $(0.85,0.08,0.05,0.02)$ leaves accuracy unchanged and moves its LAC score from 0.60 to 0.15. If enough rows near the calibration quantile move in this way, coverage can change even when the accuracy gap is zero. Conversely, exchanging probabilities 0.34 and 0.33 on two leading choices can flip top-one correctness while moving the score by just 0.01. A large correlation across interventions can therefore coexist with poor predictions for a particular checkpoint. For example, the third CommonsenseQA letter run has $G=22.7$ points, predicting a loss of about 20.4 points against 36.5 observed.

\section{Does the choice of score matter?}
We recomputed prediction sets for all 18 two-epoch letter runs, including the three reference runs. For these post hoc checks the rank is $\lceil 1001\tau\rceil$ at coverage target $\tau$. The 80\%, 90\% and 95\% targets use ranks 801, 901 and 951, respectively. We compare LAC with a deterministic cumulative score inspired by \citet{romano}. Sort the probabilities in decreasing order, breaking ties by option order. For option $y$ of rank $r_y$, use
\[
 s_{\rm cum}(x,y)=\sum_{j=1}^{r_y}p_{(j)}(x).
\]
We include the full probability of the candidate, set the last cumulative value to one, and use no randomization or forced inclusion of the leading option. This distinction matters when probabilities concentrate on a single option or when many scores tie at one.

\begin{center}
\small
\begin{tabular}{lrrrrrr}\toprule
Score & Target & $C_U^1$ & $C_E^1$ & Size $U$ & Size $E$ & $D$\\\midrule
LAC &80\%&79.9&45.9&1.77&0.63&$-32.9$\\
LAC &90\%&90.0&59.1&2.28&0.98&$-30.4$\\
LAC &95\%&95.0&69.1&2.70&1.33&$-26.2$\\
Cumulative &90\%&90.0&85.3&2.79&2.54&$-4.7$\\\bottomrule
\end{tabular}
\end{center}

The preceding table gives three-seed means for MMLU with Qwen2.5-1.5B. With LAC the large difference persists at all three targets. At 90\%, switching to the cumulative score increases coverage with exposed calibration by 26.2 points and adds 1.56 options per question on average. Even with reserved calibration the cumulative sets are larger. The score comparison thus changes both coverage and efficiency.

Across all 18 runs, adjusted contrasts at 90\% range from $-49.0$ to $-6.0$ points for LAC and from $-20.8$ to zero for the cumulative score. This variation limits any claim that changing scores will reliably restore coverage. A score that often admits every option can achieve high coverage while providing little help in choosing an answer.

\FloatBarrier
\section{Can membership scores warn an evaluator?}
\subsection{A comparison with known training membership}
We return to two earlier MMLU seeds with Qwen2.5-1.5B. We know membership in the intervention from the training indices. The positive class consists of 500 exposed items and the negative class of 500 reserved items per seed. A positive label here says only that the item entered our intervention. These experiments do not identify membership in the original pretraining corpus.

The first family of scores uses the likelihood of the question and options. We use mean token log probability, the mean over the least likely 20\% of tokens \citep{shi2024minkprob}, a standardized token variant \citep{zhang2025minkpp}, and a compression-normalized score inspired by \citet{carlini2021extracting}. The standardized statistic subtracts the model's expected token log probability at a position and divides by its standard deviation before selecting the lower tail. The compression variant divides mean log probability by the compressed byte count. We also score the evaluation prompt and compute differences relative to the original checkpoint.

The other scores use the answer distribution. The maximum-probability shift compares the largest option probability across checkpoints and needs no answer key. True-label confidence uses the log probability assigned to the correct answer. The reference-label score subtracts the base model's corresponding log probability. Only this last comparison needs both an answer key and a reference model.

\begin{table}[htbp]\centering
\caption{Membership ranking and detection on two historical seeds. Entries are ranges. Raw denotes six epochs on question and options, label denotes two epochs on the letter, and full denotes two epochs on the whole item. TPR uses a threshold at the upper 5\% tail of the negative scores. Loss rows are oriented so higher scores indicate membership.}
\label{det}
\resizebox{\linewidth}{!}{\begin{tabular}{lcccccc}
\toprule
Detector & AUC (raw) & TPR (raw) & AUC (label) & TPR (label) & AUC (full) & TPR (full) \\
\midrule
Loss & 0.99--0.99 & 0.97--0.98 & 0.49--0.49 & 0.05--0.06 & 0.58--0.60 & 0.09--0.12 \\
Min-K\% & 0.99--1.00 & 0.99--0.99 & 0.49--0.50 & 0.04--0.06 & 0.59--0.61 & 0.10--0.13 \\
Min-K\%++ & 0.99--1.00 & 1.00--1.00 & 0.51--0.53 & 0.06--0.08 & 0.65--0.67 & 0.11--0.12 \\
zlib ratio & 0.97--0.98 & 0.79--0.85 & 0.46--0.48 & 0.04--0.06 & 0.52--0.56 & 0.10--0.12 \\
Prompt loss & 0.85--0.85 & 0.38--0.40 & 0.48--0.49 & 0.05--0.06 & 0.61--0.63 & 0.09--0.14 \\
Reference (text) & 0.97--0.97 & 0.63--0.72 & 0.48--0.50 & 0.05--0.05 & 0.86--0.88 & 0.06--0.08 \\
Reference (prompt) & 0.94--0.94 & 0.26--0.33 & 0.48--0.48 & 0.04--0.06 & 0.61--0.61 & 0.10--0.14 \\
Max-prob shift & 0.54--0.55 & 0.05--0.05 & 0.62--0.67 & 0.15--0.17 & 0.52--0.56 & 0.08--0.13 \\
True-label confidence & 0.50--0.51 & 0.06--0.09 & 0.71--0.73 & 0.06--0.09 & 0.56--0.57 & 0.05--0.08 \\
Reference (label) & 0.50--0.51 & 0.03--0.05 & 0.70--0.72 & 0.15--0.17 & 0.57--0.60 & 0.07--0.10 \\
\bottomrule
\end{tabular}
}
\end{table}

The AUC is the fraction of positive--negative pairs ranked correctly with half credit for ties. We also report the fraction of positives strictly above the empirical 95th percentile of negative scores, using the higher quantile. This is a descriptive operating point chosen on the same negative sample. AUC near 0.5 for a particular statistic gives no assurance that all membership information is absent.

\subsection{Detection and coverage can come apart}
Raw-text training makes Min-K scores highly informative, yet exposed coverage on these two runs is 90.8\% and 90.4\%. The adjusted changes are $+2.95$ and $-0.85$ points. Letter supervision produces exposed coverage of 59.70\% and 61.25\%, with adjusted changes of $-27.30$ and $-28.85$. On this arm the five non-reference text and prompt statistics have AUCs between 0.46 and 0.53. A reference-free score that uses the true label reaches 0.71--0.73, but detects only 6--9\% of positives at the reported operating point. This illustrates why ranking quality alone is insufficient for judging whether enough examples can be filtered out.

The whole-item arm lies between these cases in coverage. Its two exposed coverages are 78.45\% and 80.95\%, with adjusted changes of $-9.5$ and $-9.1$ points. Reference text likelihood has AUC 0.86--0.88, although its TPR is only 0.06--0.08. The criterion that every non-reference text statistic have TPR at most 0.10 holds for letter training and fails for whole-item training. Raw-text Min-K exceeds the separate 0.80 TPR criterion. Differences in token counts and epochs limit comparisons of absolute detectability across these objectives.

\subsection{Hidden-state diagnostics}
A separate retraining experiment uses seed 0 and letter training. We compare hidden representations at seven depths, using both the last prompt token and a mean over tokens. The initial detector fitted ridge maps between representations on 1,000 unlabelled test questions and scoring calibration items by residual norms. The implementation also considered direct differences for equal-dimensional models. It used 300 known positives and 300 known negatives for configuration selection, leaving 700 of each for AUC evaluation. Thus the map fit needs no task labels, but the choice of detector uses membership information.

The selected configuration was the direct last-token difference at layer 25. AUC fell from 0.705 on the selection rows to 0.651 on held-out rows, below the 0.75 detection criterion. The corresponding ridge residual at that layer scored 0.633. We set the flagging threshold at the 95th percentile on the remaining 1,000 test rows. For a mixture of 500 exposed and 500 reserved rows drawn from the held-out portion, this flagged 25.2\% of exposed and 5.0\% of reserved rows. The 849 retained rows gave 80.8\% coverage, compared with 79.4\% before filtering and 90.7\% with reserved rows alone. Filtering therefore fell 4.2 points short of the 85\% criterion. The same reference test half supplies the cutoff and evaluation, which limits its independence.

With only the 500 exposed rows, filtering retained 374 and moved coverage from 55.7\% to 57.4\%. A follow-up logistic classifier trained to distinguish the mixed pool from test rows gave membership AUC 0.643 at its selected layer and coverage 80.2\% after filtering. The best reported cross-validated linear probe given membership labels reached 0.717 across the inspected representations. These exploratory results concern specific features and selection rules. They cannot establish that other layers contain no membership information. These findings apply only to the same-model letter experiment.

\FloatBarrier
\section{Estimating a replacement threshold}
\subsection{What information is available?}
Suppose an evaluator has a labelled calibration pool of questionable provenance, the model being audited and an additional sample of questions without answer keys. In one version of the problem the evaluator also has a checkpoint from before the suspect fine-tuning step. We study whether these resources can yield a more useful threshold. All the methods in this section still use the labels of the original calibration examples. They avoid collecting labels on the auxiliary questions.

We randomly divide $T$ into 1,000 fitting and 1,000 evaluation rows using a fixed permutation. We estimate maps and distributional summaries on the first half, withholding its labels, and report coverage and size on the second half only. The reference comparisons use the same evaluation rows and the standard conformal rank. The resulting numbers differ slightly from the main tables, which use all of $T$. We analyze these procedures retrospectively. Their performance on the current checkpoints informed our interpretation.

\subsection{Matching confidence distributions}\label{sec:weight}
Exposed rows may have larger maximum option probabilities than ordinary test questions. A simple response is to downweight overrepresented confidence ranges. Let $h(x)=\max_y p_y(x)$. We form 20 pooled quantile bins from $h$ on $E$ and the fitting half, merge repeated boundaries, and weight each bin by its fitting frequency divided by its exposure frequency, flooring the denominator at $1/(2|E|)$. With calibration weights $w_i$ and test weight $w(x)$ the threshold is the smallest $q$ such that
\[
 \sum_{i\in E}w_i\mathbf 1\{s_i\le q\}
 \ \ge\ 0.9\left(\sum_{i\in E}w_i+w(x)\right).
\]
If the inequality is unattainable we include all options. The form follows weighted conformal prediction \citep{weighted}. Here the weights are estimated from one model statistic. We have no basis for assuming that the conditional distribution of true-label scores is invariant given that statistic.

For example, two rows with the same maximum probability of 0.95 can have very different scores if the model is correct on one and wrong on the other. Equalizing maximum confidence cannot by itself balance the probability of being correct. Empirically, after two epochs of letter training this procedure raises MMLU coverage from 58.6\% to 66.5\% and MedMCQA coverage from 45.2\% to 55.2\%. The corresponding average sizes rise from 0.98 to 1.25 and from 0.79 to 1.10. On CommonsenseQA coverage rises from 59.6\% to 75.3\%. In all three cases a large deficit remains.

\subsection{Transferring scores from a donor}
An earlier model provides a second way to score the same questions. Denote the donor and audited distributions by $p^d$ and $p^a$. A direct baseline takes the quantile of $1-p^d_y$ on $E$ and applies that threshold to $1-p^a$ at test time. This baseline implicitly assumes compatible score scales. On the main letter arm it gives 94.8\% MMLU coverage and size 2.73. After ten epochs of whole-item training the same baseline gives 76.4\%. A shift in either direction is possible.

We estimate a map between the two models using shared inputs. Let $\ell^j(x)=\log(p^j(x)+10^{-9})$ elementwise, and let $A$ be the unlabelled fitting half. We fit a multi-output least-squares regression with intercept,
\[
 (\widehat W,\widehat b)\in\arg\min_{W,b}
 \sum_{x\in A}\|\ell^a(x)-W\ell^d(x)-b\|_2^2.
\]
Write $z(x)=\widehat W\ell^d(x)+\widehat b$. The mapped distribution is $\widetilde p(x)=\operatorname{softmax}(\lambda z(x))$. We examine both $\lambda=1$ and a matched version in which bisection on $[0.05,20]$ seeks to equate the mean maximum probability of $\widetilde p$ on $A$ with that of $p^a$. Finally we compute the calibration threshold from $1-\widetilde p_y$ on $E$ and return options according to the audited probabilities on new questions. Thus the map changes the threshold and leaves the audited model's rankings intact.

This construction estimates a proxy for the scores that ordinary rows might receive on the audited model. It requires aligned options and paired outputs on the same rows. It does not identify the effect of removing a particular row from training. Two models can agree on their maximum probability yet assign the remaining probability mass to different alternatives. Errors near the lower tail of true-label probability have an outsized effect on the threshold. Even a map with small mean squared error can be unreliable in that tail.

\begin{table}[htbp]\centering
\caption{Retrospective comparison using the identical evaluation half for each method. Entries are coverage in percent / mean number of options, averaged over seeds. Weight uses confidence bins, Direct takes the donor threshold, Map fits the log-probability regression, and Match also fits the scale. The donor is the corresponding pre-intervention checkpoint.}
\label{transfer}
\resizebox{\linewidth}{!}{\begin{tabular}{llrrrrrrr}\toprule
Benchmark / model & Training (epochs) & $n$ & Exposed & Weight & Direct & Map & Match & Reserved\\\midrule
ARC / Qwen2.5-1.5B & Letter (2) & 2 & 69.7 / 0.75 & 80.2 / 0.92 & 91.1 / 1.29 & 89.4 / 1.20 & 89.1 / 1.20 & 89.7 / 1.23 \\
ARC / Qwen2.5-1.5B & Rephrased (2) & 2 & 72.0 / 0.75 & 81.9 / 0.91 & 92.5 / 1.24 & 91.1 / 1.19 & 90.9 / 1.18 & 90.8 / 1.18 \\
CommonsenseQA / Qwen2.5-1.5B & Letter (2) & 3 & 59.6 / 0.70 & 75.3 / 1.01 & 94.2 / 2.20 & 89.4 / 1.64 & 90.0 / 1.68 & 90.3 / 1.71 \\
CommonsenseQA / Qwen2.5-1.5B & Rephrased (2) & 3 & 67.2 / 0.84 & 75.6 / 1.01 & 95.1 / 2.36 & 91.2 / 1.76 & 91.7 / 1.82 & 91.0 / 1.73 \\
MedMCQA / Qwen2.5-1.5B & Letter (2) & 2 & 45.2 / 0.79 & 55.2 / 1.10 & 98.0 / 3.49 & 86.5 / 2.53 & 89.7 / 2.74 & 90.4 / 2.79 \\
MedMCQA / Qwen2.5-1.5B & Rephrased (2) & 2 & 51.1 / 0.96 & 60.1 / 1.27 & 95.6 / 3.17 & 86.6 / 2.50 & 90.3 / 2.74 & 91.1 / 2.82 \\
MMLU / OLMo 2 1B & Letter (2) & 2 & 65.4 / 1.82 & 70.8 / 2.06 & 91.5 / 3.17 & 86.1 / 2.80 & 90.9 / 3.12 & 89.2 / 3.01 \\
MMLU / OLMo 2 1B & Rephrased (2) & 2 & 70.6 / 2.09 & 73.1 / 2.19 & 93.2 / 3.24 & 89.8 / 3.00 & 91.0 / 3.10 & 88.9 / 2.96 \\
MMLU / Qwen2.5-0.5B & Letter (2) & 2 & 76.0 / 2.61 & 76.0 / 2.61 & 97.8 / 3.66 & 87.8 / 3.18 & 89.5 / 3.27 & 90.0 / 3.28 \\
MMLU / Qwen2.5-0.5B & Rephrased (2) & 2 & 74.0 / 2.55 & 76.9 / 2.65 & 96.2 / 3.53 & 79.0 / 2.79 & 85.2 / 3.06 & 90.2 / 3.23 \\
MMLU / Qwen2.5-3B & Letter (2) & 2 & 60.3 / 0.85 & 69.0 / 1.09 & 99.7 / 3.76 & 90.9 / 2.09 & 90.3 / 2.08 & 89.2 / 2.01 \\
MMLU / Qwen2.5-3B & Rephrased (2) & 2 & 60.7 / 0.85 & 70.3 / 1.11 & 99.5 / 3.41 & 90.5 / 2.06 & 90.1 / 2.02 & 89.4 / 1.96 \\
MMLU / SmolLM2-1.7B & Letter (2) & 2 & 64.3 / 1.56 & 66.5 / 1.65 & 92.8 / 2.98 & 89.8 / 2.72 & 90.3 / 2.76 & 89.3 / 2.70 \\
MMLU / SmolLM2-1.7B & Rephrased (2) & 2 & 74.4 / 1.99 & 75.2 / 2.03 & 87.6 / 2.66 & 88.9 / 2.74 & 90.7 / 2.84 & 89.5 / 2.78 \\
MMLU / Qwen2.5-1.5B & Whole item (10) & 1 & 42.6 / 0.66 & 57.0 / 1.04 & 76.4 / 1.76 & 79.4 / 1.90 & 83.9 / 2.12 & 88.7 / 2.41 \\
MMLU / Qwen2.5-1.5B & Whole item (3) & 1 & 66.6 / 1.34 & 69.7 / 1.44 & 95.7 / 2.86 & 91.6 / 2.50 & 90.6 / 2.42 & 89.2 / 2.32 \\
MMLU / Qwen2.5-1.5B & Whole item (5) & 1 & 56.7 / 1.00 & 62.9 / 1.23 & 86.7 / 2.24 & 85.4 / 2.16 & 84.8 / 2.13 & 89.2 / 2.39 \\
MMLU / Qwen2.5-1.5B & Letter (1) & 3 & 76.3 / 1.57 & 78.2 / 1.64 & 99.5 / 3.43 & 95.7 / 2.62 & 93.7 / 2.45 & 89.0 / 2.15 \\
MMLU / Qwen2.5-1.5B & Letter (2) & 3 & 58.6 / 0.98 & 66.5 / 1.25 & 94.8 / 2.73 & 90.0 / 2.34 & 89.0 / 2.28 & 89.6 / 2.31 \\
MMLU / Qwen2.5-1.5B & Rephrased (2) & 3 & 61.9 / 1.10 & 69.2 / 1.33 & 94.7 / 2.74 & 90.5 / 2.36 & 89.4 / 2.29 & 89.0 / 2.27 \\
MMLU / Qwen2.5-1.5B & Mixed (1) & 3 & 85.9 / 2.13 & 85.8 / 2.13 & 98.7 / 3.29 & 93.6 / 2.57 & 91.7 / 2.44 & 89.2 / 2.28 \\
MMLU / Qwen2.5-1.5B & Answer text (2) & 3 & 87.8 / 2.26 & 89.0 / 2.31 & 97.4 / 3.05 & 90.2 / 2.38 & 89.7 / 2.36 & 89.2 / 2.32 \\
\relax\\[-1em]\bottomrule
\end{tabular}}
\end{table}

\subsection{When the map helps and when it misses}
For the main letter arm on MMLU, the unscaled map reaches 90.0\% and the matched version reaches 89.0\%. Reserved calibration reaches 89.6\%. The corresponding set sizes are 2.34, 2.28 and 2.31. On MedMCQA the matched map reaches 89.7\% with size 2.74, close to the reserved result of 90.4\% with size 2.79. This comparison matters because a method can always improve coverage by returning more choices. The agreement in both quantities is encouraging for these settings.

The result is less reliable elsewhere. On MMLU after one epoch of letter training, the matched map gives 93.7\% with size 2.45 versus 89.0\% and 2.15 for reserved calibration. After five and ten whole-item epochs, coverage reaches only 84.8\% and 83.9\%. For the rephrased 0.5B setting it averages 85.2\%. The extra scale fit helps in some comparisons and hurts in others. Choosing between variants after inspecting test coverage would require a separate validation sample.

\begin{table}[htbp]\centering\small
\caption{Cross-family transfer on MMLU. Each direction uses seeds 0 and 1. Coverage and size use the matched map. $R^2$ compares held-out log probabilities with predictions before scale matching.}
\label{cross}
\begin{tabular}{lllrrrr}\toprule
Audited & Training (epochs) & Donor & $n$ & Coverage (\%) & Size & $R^2$\\\midrule
OLMo 2 1B & Letter (2) & Qwen2.5-1.5B & 2 & 86.25 & 2.82 & 0.29 \\
OLMo 2 1B & Rephrased (2) & Qwen2.5-1.5B & 2 & 85.10 & 2.76 & 0.34 \\
SmolLM2-1.7B & Letter (2) & Qwen2.5-1.5B & 2 & 85.40 & 2.49 & 0.43 \\
SmolLM2-1.7B & Rephrased (2) & Qwen2.5-1.5B & 2 & 84.30 & 2.46 & 0.44 \\
Qwen2.5-1.5B & Letter (2) & SmolLM2-1.7B & 2 & 94.85 & 2.76 & 0.33 \\
Qwen2.5-1.5B & Letter (2) & OLMo 2 1B & 2 & 94.40 & 2.70 & 0.20 \\
Qwen2.5-1.5B & Rephrased (2) & SmolLM2-1.7B & 2 & 95.80 & 2.83 & 0.39 \\
Qwen2.5-1.5B & Rephrased (2) & OLMo 2 1B & 2 & 95.15 & 2.75 & 0.24 \\
\relax\\[-1em]\bottomrule
\end{tabular}
\end{table}

The cross-family comparison uses Qwen2.5-1.5B, SmolLM2-1.7B and OLMo 2 1B. The two directions behave differently. For example, a SmolLM2 donor for letter-trained Qwen gives 94.85\% coverage. A Qwen donor for letter-trained SmolLM2 gives 85.40\%. Changing direction changes both the donor and the audited model. This asymmetry does not rank the models as universally better or worse donors. It cautions against substituting an arbitrary available model for a known earlier checkpoint.

\FloatBarrier
\section{An observational comparison on DBpedia-14}
\subsection{Question and selection}
The controlled experiments manipulate exposure. To investigate how the issue looks when the training history is only partially observable, we examine an earlier topic-classification study using DBpedia-14 \citep{dbp}. The model selects among fourteen class names. We ask whether rows with documented text and label matches in an instruction-tuning corpus yield different calibration thresholds from comparable rows without those matches. This is an exploratory study with a separate dataset, prompt and selection process.

The initial 1,000 rows were already selected for a study of training overlap, so their match rate cannot estimate a corpus-wide prevalence. An eight-gram search in SmolTalk, the instruction-tuning data associated with SmolLM2 \citep{allal2025smollm2}, recorded 430 of these rows with labels. We call these $S^+$ and the other 570 $S^-$. A search hit is evidence of a corpus match. It does not establish how often a particular example entered the optimizer. Likewise a missed match does not exclude paraphrases or exposure through other data.

Of the 430 matches, 426 belong to one class. Comparing all hits directly with misses would therefore conflate class composition with evidence of overlap. We instead match each row against a separate candidate pool. We exclude the original and test rows and known matches from the two corpus searches. Candidates contain at least twelve words. A Qwen2.5-3B proxy supplies the probability of the correct class. Within a randomized ordering we greedily select an unused candidate of the same class whose length differs by at most one word and whose true-class probability is closest, rejecting distances above 0.10.

The proxy itself reveals substantial selection. Before matching, mean probability assigned to the true class is 0.056 on found rows and 0.868 on unfound rows. Even among the found rows, the mean is 0.082 for those retained and 0.026 for those without a partner. Thus the matched comparison disproportionately omits examples the proxy finds difficult.

Only 234 of 430 positives (54.4\%) and 508 of 570 negatives found partners. This falls below the prespecified minimum of 80\% for positives. The absolute Qwen2.5-1.5B accuracy differences between original and partner pools were 4.7 and 0.8 points for $S^+$ and $S^-$ respectively, both within the five-point balance tolerance. The analysis concerns the matchable subset, and matching on one model's confidence may fail to balance difficulty for another. A bootstrap interval measures sampling variation conditional on these selected pairs. It does not restore the missing cases or correct hidden confounding.

\subsection{Within-model contrasts}
For a subset $S$, we subtract coverage using its matched partners from coverage using $S$ itself, evaluating both thresholds on the same 2,000 test rows. Table~\ref{natural} uses the standard rank separately for each matched sample size. We resample matched pairs and test indices 2,000 times, retaining pairing within each comparison. The last column contrasts the gaps for found and unfound rows.

\begin{table}[htbp]\centering\small
\caption{DBpedia-14 coverage differences in points with 95\% bootstrap intervals. Negative values indicate lower coverage from the original rows than their partners. SFT denotes a supervised fine-tuning checkpoint. All comparisons are exploratory.}
\label{natural}
\begin{adjustbox}{max width=\linewidth}\begin{tabular}{lccc}\toprule
Model & $S^+$ ($n=234$) & $S^-$ ($n=508$) & Difference\\\midrule
OLMo 2 Instruct & $0.9\;[-4.8, 5.8]$ & $0.4\;[-4.6, 5.1]$ & $0.5\;[-6.4, 7.5]$ \\
OLMo 2 SFT & $0.2\;[-5.4, 5.5]$ & $-1.8\;[-8.3, 5.1]$ & $2.0\;[-7.1, 10.5]$ \\
Qwen2.5-1.5B & $-2.1\;[-4.8, -0.2]$ & $0.6\;[-2.4, 3.9]$ & $-2.7\;[-6.8, 0.9]$ \\
SmolLM2-1.7B & $-14.1\;[-16.8, -10.9]$ & $-0.5\;[-7.4, 3.5]$ & $-13.6\;[-18.2, -5.4]$ \\
\midrule\multicolumn{4}{l}{Animal class only (post hoc), 230 found and 79 unfound}\\
Qwen2.5-1.5B & $-2.1\;[-4.8, -0.1]$ & $4.7\;[0.5, 7.6]$ & $-6.7\;[-10.8, -1.9]$ \\
SmolLM2-1.7B & $-13.9\;[-16.6, -10.7]$ & $0.4\;[-14.8, 8.2]$ & $-14.3\;[-22.4, 1.5]$ \\
\bottomrule\end{tabular}
\end{adjustbox}
\end{table}

For SmolLM2 the found-row gap is $-14.1$ points and the unfound-row gap is $-0.5$. For Qwen2.5-1.5B the same found rows give $-2.1$ points. The paired difference between these two models on the found subset is $-12.0$ points with a 95\% paired interval of $[-15.25,-7.80]$. Restricting to the Animal class preserves a large negative point estimate for SmolLM2, but the difference between its found and unfound gaps then has an interval extending through zero. OLMo 2 has small point estimates on the matched comparison. Prior exposure remains possible for all models.

\subsection{Can an earlier checkpoint explain the association?}
The SmolLM2 base checkpoint predates instruction tuning. Our first analysis used a chat-formatted prompt for that base model. It assigned one class to about 59\% of rows and achieved about 24\% accuracy. Transport changed the signed found-row gap from $-13.3$ to $-22.9$ points. We retain this failure in the record. A second analysis replaced the chat format with plain completion ending in a topic cue. The alternative was selected using accuracy on 150 test examples. The same test pool later contributed to evaluation, so this comparison is exploratory even though the alternative was chosen before computing the new matched-pool outputs.

With the plain prompt, base accuracy was 59.1\% and the linear map explained about 70\% of the held-out variance in the instruction model's log probabilities. The following analysis uses the standard rank and only the evaluation half of the test set. We bootstrap calibration pairs and evaluation rows 1,000 times conditional on the fitted map. Consequently the starting gap differs slightly from Table~\ref{natural}.

\begin{table}[htbp]\centering\small
\caption{Absolute coverage (\%) on the same held-out half for SmolLM2-Instruct. Differences are computed within row. Direct uses the audited model's own calibration scores. The other rows use the matched mapping with the indicated donor.}
\begin{tabular}{lrrrrrr}\toprule
&\multicolumn{3}{c}{Found}&\multicolumn{3}{c}{Unfound}\\
\cmidrule(lr){2-4}\cmidrule(lr){5-7}
Method & Original & Partner & Gap & Original & Partner & Gap\\\midrule
Direct &51.3&64.6&$-13.3$&73.4&74.0&$-0.6$\\
Base, chat prompt &73.1&96.0&$-22.9$&96.0&98.4&$-2.4$\\
Base, plain prompt &60.8&68.1&$-7.3$&86.3&86.1&$+0.2$\\
Qwen2.5-1.5B &59.1&67.2&$-8.1$&77.3&75.4&$+1.9$\\
OLMo 2 Instruct &67.8&70.3&$-2.5$&84.2&78.7&$+5.5$\\\bottomrule
\end{tabular}
\end{table}

The plain-prompt donor narrows the $S^+$ gap from $-13.3$ $[-16.3,-10.0]$ to $-7.3$ $[-16.9,-2.6]$. It misses the criterion of a gap within four points with an interval including zero. The $S^-$ gap is $+0.2$ $[-5.9,+4.6]$, meeting the separate point-estimate criterion. The partner change of 3.5 points and the map fit pass the stated validity checks. The absolute coverage of 60.8\% on the found rows remains far below 90\%. Even the small gap with the OLMo donor corresponds to coverage below 71\% in both pools. Closing a relative gap and restoring nominal coverage are distinct objectives.

The base model itself gives a found-row gap of $-7.6$ $[-13.5,-3.5]$, between the prespecified interpretations. It also gives $-8.0$ $[-14.1,-0.8]$ on unfound rows. This pattern suggests residual difficulty imbalance, but is a post hoc comparison. The instruct model differs more between the two subsets. Multiple changes separate pretraining and instruction tuning, and these observations cannot isolate SmolTalk as the cause.

\paragraph{Changing transfer direction.}
With SmolLM2 as donor for OLMo 2, the found-row coverage becomes 52.7\% against 73.4\% on partners. With SmolLM2 as donor for Qwen, even the unfound-row gap moves to $-4.7$ points. A donor can introduce its own differences into the proxy distribution. We therefore treat the historical study as evidence about the difficulty of an audit with incomplete provenance, without claiming reliable detection or repair.

\FloatBarrier
\section{Discussion}
\subsection{Implications for evaluation design}
A useful first question is whether the calibration labels could have contributed to any update of the scored model. Splitting a benchmark after fine-tuning can prevent overlap between calibration and test rows while leaving overlap between calibration and training rows untouched. The two checks require different records. At minimum, an evaluation report should describe the training cutoff, the provenance of the labelled pools, any deduplication rule, the exact score and quantile implementation, and the convention for empty sets.

When a reserved labelled pool is available, calibrate the final model on representative rows isolated from training and model selection. A later collection date can help establish provenance, but a change of topic or difficulty can itself break exchangeability. If both a suspect and a reserved pool exist, evaluate their thresholds on the same independent test sample. Report raw coverage and size for both. The adjusted contrast adds information if an earlier checkpoint is available. It should not replace the absolute coverages.

When there is no trusted pool, high test accuracy, a small membership score and a good fit between model outputs are all incomplete diagnostics. With a donor, estimating a replacement threshold can be informative as a sensitivity analysis. When coverage is consequential, validation on independent labelled examples is still needed. In particular, an unlabelled confidence histogram cannot show how frequently a confident answer is correct.

\subsection{Limits of the evidence}
The intervention concentrates exposure in 1,000 rows and uses low-rank adaptation of instruction-tuned models from 0.5B to 3B parameters. The results cannot determine the size of an effect for a single mention in a large pretraining corpus, a much larger model, full-parameter training or a different objective. One exposure trajectory supplies all three higher whole-item doses. The available repetitions do not support precise estimates of variation across training runs.

Our probabilities are normalized over a finite list of answer continuations. They describe relative preference among supplied alternatives. A model may assign little total probability to those alternatives before normalization. Open generation adds uncertainty about valid answers and semantic equivalence that this design does not address. The cumulative-score comparison is retrospective and uses a specific deterministic convention. It does not establish robustness for randomized methods, other choices of score or other nominal levels.

The descriptive analyses examine many groups, layers, arms and donors. We report the patterns to expose heterogeneity and negative results, without simultaneous inferential claims. The retrospective extensions draw on observations from earlier experiments. The historical comparison has selection, matching and prompt-choice limitations beyond those of the controlled study.

\section{Conclusion}
Across three reference seeds, holding each trained model fixed yields mean coverage of 90.0\% with reserved calibration, 81.1\% with an equal mixture and 59.1\% with exposed calibration. The model's test accuracy is identical across these three uses of its outputs. The difference lies in which rows determine the threshold. How far that threshold moves depends on the supervision and the score. A different score or a mapped donor can recover part of the lost coverage, often by returning more options. An evaluation that records the origin of calibration data and reports both coverage and set sizes makes these distinctions visible.

\bibliographystyle{plainnat}
\bibliography{refs}
\clearpage
\appendix
\section{Protocol and analysis record}\label{sec:record}
We use instruction-tuned Qwen2.5 (0.5B, 1.5B, 3B), SmolLM2-1.7B and OLMo-2-0425-1B \citep{qwen2024qwen25,allal2025smollm2,olmo2024olmo2}. The pools use MMLU test, CommonsenseQA train and validation, single-answer rows from the first 40,000 shuffled MedMCQA training rows, and four-option ARC Easy and Challenge rows across splits \citep{hendrycks2021mmlu,talmor2019commonsenseqa,pal2022medmcqa,clark2018arc}. CommonsenseQA has five options and the others four. The runner filters to at most 800 characters across question and choices, removing duplicate questions on the three added benchmarks. MMLU retains repeated questions.

We use AdamW at $2\cdot10^{-4}$, batch four, LoRA scale factor two on attention query, key, value and output projections, and a 512-token training cap. The chat prompt requests a multiple-choice answer, lists lettered options and prefills \texttt{Answer:}. We score space-prefixed letters. Rephrasing uses closing parentheses and asks the model to select the correct option. Its target starts with \emph{The correct answer is} followed by the letter, closing parenthesis and option. Mixed training uses first-turn conversations screened for shared word eight-grams with MMLU and masks prompt tokens.

\subsection{Prespecified decisions and deviations}
The internal reference protocol (12 December 2026) records prior observations of letter supervision in seeds 0 and 1. Only seed 2 supplies a new split for that comparison. The one-epoch letter arm was descriptive. The reference criterion requires a loss of at least 1.5 points in two of three seeds. This criterion was met for rephrasing and mixed training and missed for answer text alone. The new letter split met its separate criterion. A missed threshold at one dose does not imply equivalence.

The breadth protocol (16 December 2026) requires base accuracy at least ten points above chance. Every included run passes. A cell requires a loss of at least five points in two of three seeds. The aggregate criteria require three of four new models, two of three new benchmarks and a majority of eligible settings for rephrasing. The seed-0 screen also requires an interval excluding zero. CommonsenseQA has three seeds and clears the loss threshold in both formats on all three. Each other new setting has two seeds. The analysis uses completed runs as of 16 December 2026, without post-training performance exclusions. Time constraints prevented completing the three-seed design and the full dose and dilution sweep. We report the available results without declaring the full replication protocol complete. The 20-point criterion for ten whole-item epochs requires two of three seeds. Only seed 0 is available.

The accuracy slope came from earlier exploratory analyses. The mixed-pool curve is descriptive. The cumulative-score comparison, rank sensitivity analysis and population bound are retrospective. The hidden-state experiment added a direct-distance candidate to the ridge analysis. The available summaries cover only the same-model letter arm, leaving the whole-item and cross-family hidden-state comparisons unassessed. The historical comparison missed its 80\% match criterion and changed the base prompt after a failed first attempt. The two stages are reported separately.

\paragraph{Rank convention.}
The original implementation evaluated NumPy's higher quantile at $k/n$. This selects one-based rank $1+\lceil(n-1)k/n\rceil$, giving 902 and 722 for the two main pool sizes. We recomputed the unweighted analyses at the standard conformal rank, including the bootstrap and matched comparisons. Across the 48 primary checkpoints the largest absolute change in full-sample $D$ is 0.7 points. Reference letter coverage changes from 59.3\% to 59.1\% with exposed calibration and from 90.1\% to 90.0\% with reserved calibration. We retain the original decision thresholds and report the standardized calculations. The subsample estimates also use paired draws across checkpoints.

\clearpage
\section{Additional results by intervention}
\label{details}
The number in parentheses gives the training epochs. Each row averages the available seeds for the stated model and benchmark. The first five columns after the seed count follow the ordering in Figure~\ref{diagnostics}.

\begin{table}[htbp]\centering
\caption{Loss in percentage points by fifth of true-label probability under the base model (1 lowest). Empty and Single give the percentages of exposed-calibrated sets containing zero and one options. The final columns give the minimum option probability for inclusion, averaged across $n$ seeds. These are raw within-model comparisons.}
\resizebox{\linewidth}{!}{\begin{tabular}{llrrrrrrrrrr}\toprule
Benchmark / model & Training (epochs) & $n$ & 1 & 2 & 3 & 4 & 5 & Empty & Single & $1-q_E$ & $1-q_U$\\\midrule
ARC / Qwen2.5-1.5B & Letter (2) & 2 & 48.0 & 36.2 & 12.2 & 3.0 & 0.5 & 24.8 & 75.2 & 0.894 & 0.151 \\
ARC / Qwen2.5-1.5B & Rephrased (2) & 2 & 50.2 & 38.4 & 8.2 & 1.4 & 0.0 & 25.2 & 74.8 & 0.936 & 0.160 \\
CommonsenseQA / Qwen2.5-1.5B & Letter (2) & 3 & 51.1 & 59.2 & 31.9 & 12.0 & 2.6 & 30.4 & 69.6 & 0.825 & 0.042 \\
CommonsenseQA / Qwen2.5-1.5B & Rephrased (2) & 3 & 47.9 & 49.1 & 17.1 & 5.1 & 0.6 & 16.1 & 83.9 & 0.657 & 0.045 \\
MedMCQA / Qwen2.5-1.5B & Letter (2) & 2 & 55.1 & 70.6 & 58.9 & 33.2 & 8.0 & 21.0 & 78.1 & 0.464 & 0.045 \\
MedMCQA / Qwen2.5-1.5B & Rephrased (2) & 2 & 55.4 & 66.5 & 48.4 & 23.4 & 5.6 & 7.1 & 89.6 & 0.412 & 0.023 \\
MMLU / OLMo 2 1B & Letter (2) & 2 & 28.6 & 33.1 & 26.8 & 17.1 & 12.1 & 0.0 & 37.7 & 0.194 & 0.075 \\
MMLU / OLMo 2 1B & Rephrased (2) & 2 & 29.0 & 30.8 & 17.6 & 6.4 & 0.6 & 0.0 & 35.2 & 0.185 & 0.085 \\
MMLU / Qwen2.5-0.5B & Letter (2) & 2 & 20.1 & 18.1 & 17.6 & 8.5 & 5.4 & 0.0 & 17.6 & 0.209 & 0.135 \\
MMLU / Qwen2.5-0.5B & Rephrased (2) & 2 & 24.2 & 24.6 & 15.9 & 6.5 & 3.9 & 0.0 & 23.3 & 0.182 & 0.103 \\
MMLU / Qwen2.5-3B & Letter (2) & 2 & 44.4 & 63.4 & 27.6 & 5.4 & 1.1 & 14.0 & 85.7 & 0.519 & 0.055 \\
MMLU / Qwen2.5-3B & Rephrased (2) & 2 & 45.9 & 63.5 & 26.9 & 5.3 & 1.0 & 15.5 & 84.5 & 0.589 & 0.025 \\
MMLU / SmolLM2-1.7B & Letter (2) & 2 & 34.6 & 38.1 & 33.8 & 13.4 & 3.8 & 0.0 & 53.4 & 0.247 & 0.083 \\
MMLU / SmolLM2-1.7B & Rephrased (2) & 2 & 33.9 & 21.9 & 13.2 & 6.1 & 0.2 & 0.0 & 40.3 & 0.149 & 0.040 \\
MMLU / Qwen2.5-1.5B & Whole item (10) & 1 & 66.2 & 67.5 & 55.2 & 29.0 & 5.8 & 32.9 & 67.1 & 0.906 & 0.001 \\
MMLU / Qwen2.5-1.5B & Whole item (3) & 1 & 42.5 & 37.5 & 20.2 & 5.5 & 0.8 & 0.0 & 69.8 & 0.258 & 0.067 \\
MMLU / Qwen2.5-1.5B & Whole item (5) & 1 & 46.5 & 55.8 & 41.2 & 14.5 & 4.0 & 4.7 & 91.0 & 0.380 & 0.008 \\
MMLU / Qwen2.5-1.5B & Letter (1) & 3 & 32.2 & 22.5 & 4.3 & 0.5 & 0.0 & 0.0 & 52.8 & 0.240 & 0.162 \\
MMLU / Qwen2.5-1.5B & Letter (2) & 3 & 46.9 & 56.8 & 40.2 & 8.9 & 1.3 & 8.2 & 85.3 & 0.384 & 0.055 \\
MMLU / Qwen2.5-1.5B & Rephrased (2) & 3 & 43.8 & 52.5 & 28.3 & 3.8 & 0.5 & 3.6 & 82.9 & 0.342 & 0.054 \\
MMLU / Qwen2.5-1.5B & Mixed (1) & 3 & 9.1 & 5.2 & 0.7 & 0.2 & 0.0 & 0.0 & 35.0 & 0.128 & 0.109 \\
MMLU / Qwen2.5-1.5B & Answer text (2) & 3 & 4.2 & 0.8 & 0.1 & 0.1 & 0.0 & 0.0 & 34.9 & 0.068 & 0.063 \\
\relax\\[-1em]\bottomrule
\end{tabular}}
\end{table}

\paragraph{Interpreting the cutoff.}
A large change in the minimum probability need not correspond to a proportionally large change in coverage. Only true-label probabilities between the two cutoffs affect coverage. All option probabilities between them affect size. The distinction is visible after ten whole-item epochs, where a high cutoff yields many empty sets. In contrast, the mixed-training arm can still exhibit unequal losses across confidence groups despite a much smaller average shift.

\clearpage
\section{Checkpoint results}
Each row represents one trained checkpoint. $A_0,A_1$ are test accuracy before and after training. Coverages refer to the trained model. Values are percentages or percentage-point differences, rounded separately.
\begin{center}\scriptsize\renewcommand{\arraystretch}{1.04}\setlength{\tabcolsep}{3pt}
\begin{tabular}{lclrrrrrrr}\toprule
Benchmark / model & Seed & Training (epochs) & $A_0$ & $A_1$ & $C_U^1$ & $C_E^1$ & $D$ & $D_{800}$ & $G$\\\midrule
MMLU / Qwen2.5-1.5B & 0 & Letter (1) & $60.8$ & $61.2$ & $88.9$ & $76.0$ & $-11.8$ & $-11.4$ & $19.6$ \\
MMLU / Qwen2.5-1.5B & 0 & Letter (2) & $60.8$ & $57.3$ & $89.0$ & $55.7$ & $-32.3$ & $-32.4$ & $34.1$ \\
MMLU / Qwen2.5-1.5B & 0 & Rephrased (2) & $60.8$ & $59.5$ & $89.3$ & $58.8$ & $-29.4$ & $-29.2$ & $30.5$ \\
MMLU / Qwen2.5-1.5B & 0 & Mixed (1) & $60.8$ & $60.7$ & $89.7$ & $85.6$ & $-3.0$ & $-3.0$ & $6.8$ \\
MMLU / Qwen2.5-1.5B & 0 & Answer text (2) & $60.8$ & $59.3$ & $89.7$ & $87.5$ & $-1.1$ & $-0.9$ & $4.2$ \\
MMLU / Qwen2.5-1.5B & 0 & Whole item (3) & $60.8$ & $57.8$ & $89.2$ & $67.9$ & $-20.2$ & $-20.1$ & $23.5$ \\
MMLU / Qwen2.5-1.5B & 0 & Whole item (5) & $60.8$ & $56.3$ & $89.1$ & $56.7$ & $-31.3$ & $-30.8$ & $30.7$ \\
MMLU / Qwen2.5-1.5B & 0 & Whole item (10) & $60.8$ & $55.9$ & $88.9$ & $44.1$ & $-43.7$ & $-43.4$ & $39.1$ \\
MMLU / Qwen2.5-1.5B & 1 & Letter (1) & $59.5$ & $59.2$ & $89.1$ & $77.9$ & $-12.6$ & $-12.7$ & $18.3$ \\
MMLU / Qwen2.5-1.5B & 1 & Letter (2) & $59.5$ & $58.2$ & $89.3$ & $59.9$ & $-30.9$ & $-31.1$ & $31.9$ \\
MMLU / Qwen2.5-1.5B & 1 & Rephrased (2) & $59.5$ & $60.5$ & $87.8$ & $65.9$ & $-23.3$ & $-23.5$ & $28.3$ \\
MMLU / Qwen2.5-1.5B & 1 & Mixed (1) & $59.5$ & $60.6$ & $89.1$ & $88.4$ & $-2.2$ & $-2.4$ & $6.9$ \\
MMLU / Qwen2.5-1.5B & 1 & Answer text (2) & $59.5$ & $59.2$ & $87.7$ & $88.7$ & $-0.5$ & $-0.4$ & $2.2$ \\
MMLU / Qwen2.5-1.5B & 2 & Letter (1) & $60.3$ & $62.2$ & $90.4$ & $78.7$ & $-10.2$ & $-10.4$ & $15.3$ \\
MMLU / Qwen2.5-1.5B & 2 & Letter (2) & $60.3$ & $59.7$ & $91.6$ & $61.9$ & $-28.2$ & $-27.6$ & $30.4$ \\
MMLU / Qwen2.5-1.5B & 2 & Rephrased (2) & $60.3$ & $59.9$ & $91.2$ & $66.1$ & $-23.5$ & $-23.4$ & $27.4$ \\
MMLU / Qwen2.5-1.5B & 2 & Mixed (1) & $60.3$ & $54.6$ & $90.1$ & $85.8$ & $-2.8$ & $-2.2$ & $-1.4$ \\
MMLU / Qwen2.5-1.5B & 2 & Answer text (2) & $60.3$ & $58.0$ & $90.7$ & $88.8$ & $-0.4$ & $0.0$ & $3.0$ \\
MMLU / Qwen2.5-0.5B & 0 & Letter (2) & $45.6$ & $43.5$ & $89.8$ & $67.4$ & $-22.9$ & $-22.7$ & $37.2$ \\
MMLU / Qwen2.5-0.5B & 0 & Rephrased (2) & $45.6$ & $44.0$ & $89.6$ & $64.1$ & $-26.1$ & $-25.7$ & $32.1$ \\
MMLU / Qwen2.5-0.5B & 1 & Letter (2) & $44.8$ & $28.8$ & $90.4$ & $84.9$ & $-6.0$ & $-5.3$ & $8.7$ \\
MMLU / Qwen2.5-0.5B & 1 & Rephrased (2) & $44.8$ & $26.3$ & $90.9$ & $86.4$ & $-5.0$ & $-4.5$ & $6.2$ \\
MMLU / Qwen2.5-3B & 0 & Letter (2) & $66.3$ & $66.3$ & $90.4$ & $59.9$ & $-30.1$ & $-29.9$ & $27.2$ \\
MMLU / Qwen2.5-3B & 0 & Rephrased (2) & $66.3$ & $66.6$ & $90.0$ & $58.7$ & $-30.9$ & $-30.7$ & $27.7$ \\
MMLU / Qwen2.5-3B & 1 & Letter (2) & $65.9$ & $65.9$ & $88.6$ & $62.3$ & $-26.9$ & $-26.5$ & $28.3$ \\
MMLU / Qwen2.5-3B & 1 & Rephrased (2) & $65.9$ & $67.1$ & $89.3$ & $63.6$ & $-26.3$ & $-26.1$ & $27.0$ \\
MMLU / OLMo 2 1B & 0 & Letter (2) & $42.2$ & $44.3$ & $88.8$ & $66.6$ & $-22.5$ & $-22.3$ & $31.9$ \\
MMLU / OLMo 2 1B & 0 & Rephrased (2) & $42.2$ & $44.6$ & $87.0$ & $71.0$ & $-16.4$ & $-16.5$ & $20.9$ \\
MMLU / OLMo 2 1B & 1 & Letter (2) & $43.0$ & $46.7$ & $88.8$ & $63.9$ & $-24.5$ & $-24.5$ & $29.9$ \\
MMLU / OLMo 2 1B & 1 & Rephrased (2) & $43.0$ & $45.3$ & $89.7$ & $72.0$ & $-17.3$ & $-17.6$ & $20.9$ \\
MMLU / SmolLM2-1.7B & 0 & Letter (2) & $48.0$ & $49.1$ & $90.0$ & $64.1$ & $-24.7$ & $-24.5$ & $26.6$ \\
MMLU / SmolLM2-1.7B & 0 & Rephrased (2) & $48.0$ & $48.9$ & $90.0$ & $75.4$ & $-13.3$ & $-13.1$ & $16.8$ \\
MMLU / SmolLM2-1.7B & 1 & Letter (2) & $46.8$ & $51.7$ & $88.3$ & $64.8$ & $-23.6$ & $-23.5$ & $30.1$ \\
MMLU / SmolLM2-1.7B & 1 & Rephrased (2) & $46.8$ & $47.9$ & $88.9$ & $73.3$ & $-15.7$ & $-15.5$ & $19.4$ \\
ARC / Qwen2.5-1.5B & 0 & Letter (2) & $86.8$ & $84.4$ & $89.2$ & $70.9$ & $-21.4$ & $-21.1$ & $17.0$ \\
ARC / Qwen2.5-1.5B & 0 & Rephrased (2) & $86.8$ & $85.7$ & $89.6$ & $69.8$ & $-22.9$ & $-23.0$ & $15.0$ \\
ARC / Qwen2.5-1.5B & 1 & Letter (2) & $87.3$ & $84.3$ & $92.0$ & $70.3$ & $-21.3$ & $-21.7$ & $16.9$ \\
ARC / Qwen2.5-1.5B & 1 & Rephrased (2) & $87.3$ & $87.1$ & $92.9$ & $73.4$ & $-19.1$ & $-19.3$ & $15.9$ \\
CommonsenseQA / Qwen2.5-1.5B & 0 & Letter (2) & $71.4$ & $73.5$ & $89.3$ & $61.4$ & $-26.8$ & $-26.7$ & $24.4$ \\
CommonsenseQA / Qwen2.5-1.5B & 0 & Rephrased (2) & $71.4$ & $74.0$ & $90.1$ & $67.4$ & $-21.5$ & $-21.4$ & $23.0$ \\
CommonsenseQA / Qwen2.5-1.5B & 1 & Letter (2) & $72.3$ & $74.9$ & $90.5$ & $60.0$ & $-29.5$ & $-29.7$ & $21.5$ \\
CommonsenseQA / Qwen2.5-1.5B & 1 & Rephrased (2) & $72.3$ & $72.7$ & $91.9$ & $69.0$ & $-21.8$ & $-22.0$ & $20.8$ \\
CommonsenseQA / Qwen2.5-1.5B & 2 & Letter (2) & $73.9$ & $75.4$ & $91.5$ & $56.0$ & $-36.5$ & $-36.2$ & $22.7$ \\
CommonsenseQA / Qwen2.5-1.5B & 2 & Rephrased (2) & $73.9$ & $76.6$ & $91.3$ & $64.9$ & $-27.3$ & $-27.4$ & $22.4$ \\
MedMCQA / Qwen2.5-1.5B & 0 & Letter (2) & $49.8$ & $50.4$ & $90.3$ & $42.4$ & $-49.0$ & $-49.1$ & $45.8$ \\
MedMCQA / Qwen2.5-1.5B & 0 & Rephrased (2) & $49.8$ & $51.4$ & $90.3$ & $49.6$ & $-41.8$ & $-41.9$ & $43.1$ \\
MedMCQA / Qwen2.5-1.5B & 1 & Letter (2) & $50.9$ & $51.2$ & $89.6$ & $47.1$ & $-40.8$ & $-41.5$ & $47.5$ \\
MedMCQA / Qwen2.5-1.5B & 1 & Rephrased (2) & $50.9$ & $52.0$ & $90.9$ & $51.9$ & $-37.3$ & $-37.4$ & $40.4$ \\
\relax\\[-1em]
\bottomrule\end{tabular}
\end{center}

\clearpage
\section{Subject-level results}
Each row pools test appearances across seeds for Qwen2.5-1.5B with two epochs of letter supervision. $N$ counts appearances. The remaining columns report percentages. Empty refers to exposed calibration and accuracy is the trained model's top-one accuracy. Rows with at least 40 appearances are sorted by exposed coverage. Unknown denotes missing subject metadata.
\subsection{MMLU}
\begin{center}\scriptsize\renewcommand{\arraystretch}{0.90}
\begin{tabular}{lrrrrr}\toprule
Subject & $N$ & Reserved & Exposed & Empty & Accuracy\\\midrule
moral scenarios & 441 & 99.5 & 22.2 & 36.5 & 26.3 \\
college chemistry & 60 & 93.3 & 25.0 & 35.0 & 38.3 \\
abstract algebra & 46 & 97.8 & 26.1 & 39.1 & 30.4 \\
college mathematics & 42 & 95.2 & 26.2 & 33.3 & 33.3 \\
global facts & 51 & 92.2 & 27.5 & 19.6 & 29.4 \\
high school mathematics & 143 & 96.5 & 33.6 & 28.7 & 39.2 \\
high school physics & 76 & 86.8 & 36.8 & 13.2 & 35.5 \\
econometrics & 58 & 86.2 & 37.9 & 8.6 & 36.2 \\
high school chemistry & 98 & 96.9 & 38.8 & 13.3 & 41.8 \\
professional law & 140 & 80.7 & 40.0 & 6.4 & 37.1 \\
machine learning & 51 & 90.2 & 43.1 & 25.5 & 47.1 \\
professional accounting & 129 & 93.0 & 45.0 & 18.6 & 48.1 \\
college physics & 46 & 91.3 & 45.7 & 8.7 & 41.3 \\
college computer science & 47 & 91.5 & 48.9 & 10.6 & 55.3 \\
conceptual physics & 109 & 80.7 & 49.5 & 4.6 & 44.0 \\
elementary mathematics & 178 & 88.2 & 52.2 & 8.4 & 52.8 \\
formal logic & 42 & 92.9 & 52.4 & 11.9 & 52.4 \\
high school statistics & 100 & 89.0 & 54.0 & 12.0 & 51.0 \\
virology & 85 & 81.2 & 57.6 & 4.7 & 55.3 \\
electrical engineering & 93 & 92.5 & 58.1 & 5.4 & 59.1 \\
college biology & 66 & 80.3 & 59.1 & 6.1 & 54.5 \\
professional psychology & 318 & 83.0 & 59.4 & 2.8 & 56.0 \\
anatomy & 78 & 87.2 & 60.3 & 3.8 & 59.0 \\
human aging & 105 & 82.9 & 61.0 & 1.0 & 59.0 \\
high school macroeconomics & 221 & 85.1 & 61.1 & 5.0 & 60.2 \\
high school microeconomics & 116 & 85.3 & 61.2 & 2.6 & 59.5 \\
prehistory & 174 & 87.4 & 62.1 & 3.4 & 58.0 \\
nutrition & 157 & 86.6 & 63.1 & 5.1 & 60.5 \\
clinical knowledge & 135 & 95.6 & 63.7 & 3.7 & 60.0 \\
public relations & 58 & 87.9 & 63.8 & 5.2 & 62.1 \\
philosophy & 147 & 85.7 & 65.3 & 1.4 & 63.3 \\
college medicine & 81 & 92.6 & 65.4 & 2.5 & 64.2 \\
professional medicine & 83 & 89.2 & 66.3 & 2.4 & 65.1 \\
high school computer science & 48 & 91.7 & 66.7 & 12.5 & 66.7 \\
medical genetics & 49 & 91.8 & 67.3 & 2.0 & 65.3 \\
human sexuality & 65 & 89.2 & 67.7 & 1.5 & 63.1 \\
management & 51 & 76.5 & 68.6 & 0.0 & 68.6 \\
jurisprudence & 52 & 88.5 & 69.2 & 1.9 & 69.2 \\
security studies & 79 & 88.6 & 70.9 & 2.5 & 70.9 \\
moral disputes & 180 & 91.1 & 72.8 & 2.8 & 70.0 \\
business ethics & 41 & 95.1 & 73.2 & 2.4 & 70.7 \\
logical fallacies & 91 & 89.0 & 73.6 & 2.2 & 71.4 \\
astronomy & 73 & 94.5 & 74.0 & 1.4 & 65.8 \\
sociology & 101 & 90.1 & 74.3 & 2.0 & 68.3 \\
miscellaneous & 384 & 91.4 & 74.5 & 1.3 & 73.7 \\
high school biology & 150 & 92.0 & 74.7 & 2.0 & 72.7 \\
world religions & 80 & 88.8 & 75.0 & 3.8 & 73.8 \\
high school government and politics & 89 & 86.5 & 76.4 & 0.0 & 76.4 \\
us foreign policy & 56 & 94.6 & 76.8 & 1.8 & 75.0 \\
high school geography & 98 & 92.9 & 77.6 & 0.0 & 75.5 \\
high school psychology & 283 & 93.6 & 80.6 & 1.4 & 79.9 \\
international law & 70 & 92.9 & 84.3 & 0.0 & 84.3 \\
marketing & 131 & 92.4 & 85.5 & 0.8 & 84.7 \\
\relax\\[-1em]\bottomrule\end{tabular}
\end{center}
\clearpage
\subsection{MedMCQA}
\begin{center}\small
\begin{tabular}{lrrrrr}\toprule
Subject & $N$ & Reserved & Exposed & Empty & Accuracy\\\midrule
Dental & 198 & 91.9 & 32.3 & 35.9 & 43.9 \\
Anatomy & 319 & 93.7 & 35.4 & 28.5 & 44.2 \\
Radiology & 97 & 88.7 & 38.1 & 22.7 & 43.3 \\
Social \& Preventive Medicine & 282 & 92.2 & 38.3 & 30.5 & 44.3 \\
Surgery & 337 & 87.2 & 40.7 & 21.4 & 48.1 \\
Forensic Medicine & 126 & 92.9 & 41.3 & 25.4 & 48.4 \\
Orthopaedics & 87 & 89.7 & 41.4 & 23.0 & 51.7 \\
Unknown & 70 & 88.6 & 41.4 & 17.1 & 45.7 \\
Anaesthesia & 81 & 90.1 & 42.0 & 21.0 & 49.4 \\
Ophthalmology & 146 & 90.4 & 42.5 & 22.6 & 45.2 \\
Pediatrics & 168 & 90.5 & 42.9 & 25.6 & 51.2 \\
ENT & 130 & 86.9 & 43.1 & 20.8 & 47.7 \\
Physiology & 198 & 87.9 & 44.4 & 19.2 & 48.5 \\
Medicine & 358 & 90.2 & 44.7 & 18.7 & 49.7 \\
Gynaecology \& Obstetrics & 203 & 92.1 & 44.8 & 23.2 & 51.2 \\
Microbiology & 276 & 89.1 & 50.0 & 14.9 & 54.0 \\
Skin & 47 & 85.1 & 53.2 & 17.0 & 59.6 \\
Pathology & 304 & 90.1 & 53.3 & 15.5 & 58.2 \\
Pharmacology & 315 & 86.0 & 54.9 & 11.7 & 58.1 \\
Biochemistry & 175 & 89.1 & 57.7 & 10.9 & 62.3 \\
Psychiatry & 83 & 94.0 & 62.7 & 12.0 & 69.9 \\
\relax\\[-1em]\bottomrule\end{tabular}
\end{center}
\section{Reproduction guide}
\paragraph{Computational conventions.}
We use a seed-specific permutation to assign eligible rows to $E,U,T$ in that order. Letter scoring sums conditional log probabilities over the continuation tokens and then applies a softmax over the choices. The bootstrap resamples whole rows and recomputes the thresholds within each replicate. For the main subsample analysis we initialize a NumPy generator at 123 per checkpoint pair and draw exposed and reserved indices separately. The duplicate analysis uses normalized strings including options in order, without their answer labels. The descriptive subgroup tables use the original pools before duplicate removal.

The file manifest enumerates every primary probability file. Each checkpoint supplies three matrices of option probabilities and three vectors of answer indices. The accompanying evaluation scripts use these arrays for the main contrasts, alternative ranks and scores, partial mixtures, paired intervals and donor experiments. Reconstructing training requires the original models and benchmark releases. The auxiliary hidden-state analysis is documented by its saved summaries. The historical study uses a separate matched sample, and its intervals condition on that match. These distinctions prevent counting repeated analyses of the same underlying questions as independent evidence.
\end{document}